\pdfoutput=1
\documentclass[11pt]{article}
\usepackage[final]{acl}   %
\usepackage{times}
\usepackage{latexsym}
\usepackage[T1]{fontenc}
\usepackage[utf8]{inputenc}
\usepackage{microtype}
\usepackage{inconsolata}
\usepackage{graphicx}
\usepackage{booktabs}
\usepackage{multirow}
\usepackage{amsmath}
\usepackage{adjustbox}
\newcommand{\nBench}{6}
\newcommand{\nLangs}{13}
\newcommand{\nPublicRuns}{26}
\newcommand{\nPublicTools}{25}

\newcommand{\nItems}{29,535}
\newcommand{\nTest}{23,628}

\newcommand{\nBelowSimple}{15}
\newcommand{\nWithSimple}{22}
\newcommand{\nCardTools}{18}
\newcommand{\nCardHigher}{15}
\newcommand{\nRomBelow}{18}
\newcommand{\nRomLowest}{16}
\newcommand{\nStylePub}{26}
\newcommand{\nShipped}{18}
\newcommand{\nSimpleBeatsBest}{2}
\newcommand{\nShippedTwenty}{10}
\newcommand{\nShippedHalf}{7}
\newcommand{\credSimple}{0.843}
\newcommand{\credBest}{0.450}
\newcommand{\phishSimple}{92.3}
\newcommand{\phishBest}{77.2}
\newcommand{\safetySimple}{0.802}
\newcommand{\safetyBest}{0.894}
\newcommand{\injectBest}{0.957}
\newcommand{\injectSimple}{0.855}
\newcommand{\emotionBest}{0.807}
\newcommand{\emotionSimple}{0.549}
\newcommand{\piiBest}{0.929}
\newcommand{\piiBestFA}{53.5}
\newcommand{\presidioFA}{83.2}
\newcommand{\scamClfFA}{99.1}
\newcommand{\scamClfRecall}{4.1}
\newcommand{\dhvaniFA}{93.4}

\newcommand{\credGapMax}{+0.159}
\newcommand{\phishGap}{+12.7}
\newcommand{\emotionGapMax}{+0.100}
\newcommand{\hardOne}{Assamese}

\newcommand{\hardFour}{Marathi}
\newcommand{\easyOne}{Indian English}
\newcommand{\easyTwo}{Hindi}

\newcommand{\safetyFlagMin}{4.6}
\newcommand{\safetyFlagMax}{67.6}

\newcommand{\llmPIIFA}{27.9}

\newcommand{\llmInject}{0.873}

\newcommand{\llmTokens}{7.3M}
\newcommand{\llmCalls}{3,795}
\newcommand{\llmUntSafety}{0.966}
\newcommand{\llmUntEmotion}{0.902}
\newcommand{\llmUntCred}{0.949}
\newcommand{\llmUntInject}{0.871}

\newcommand{\gemPIIFA}{9.1}

\newcommand{\gemInject}{0.987}
\newcommand{\gemInjectRec}{99.5}
\newcommand{\gemInjectWritten}{0.991}

\newcommand{\gemSafety}{0.996}

\newcommand{\gemTokens}{8.3M}
\newcommand{\gemCalls}{4,558}
\newcommand{\gemCostINR}{151}

\newcommand{\gemSingleTokens}{1.1M}
\newcommand{\singleN}{300}
\newcommand{\singleEmoPacked}{0.887}
\newcommand{\singleEmoSingle}{0.834}
\newcommand{\singlePhishPacked}{7}
\newcommand{\singlePhishSingle}{19}
\newcommand{\singlePhishLegit}{136}

\newcommand{\nRomSigBelow}{13}
\newcommand{\nRomSigAbove}{3}
\newcommand{\cardSignP}{0.004}
\newcommand{\nCardSig}{7}

\newcommand{\friedmanP}{<0.001}
\newcommand{\kendallW}{0.16}
\newcommand{\nRuns}{26}
\newcommand{\asBelow}{21}
\newcommand{\asBelowP}{0.002}
\newcommand{\enAbove}{20}
\newcommand{\enAboveP}{0.009}

\newcommand{\thrInjectHorizonLo}{42.8}
\newcommand{\thrInjectHorizonHi}{89.0}
\newcommand{\thrInjectHorizonFixLo}{69.1}
\newcommand{\thrInjectHorizonFixHi}{75.2}

\newcommand{\thrFoneGrow}{0.025}
\newcommand{\cueInjectSurface}{0.30}
\newcommand{\cueInjectChance}{0.28}

\newcommand{\upiScam}{39.6}
\newcommand{\upiLegit}{0.9}
\newcommand{\qSafe}{56.3}
\newcommand{\qUnsafe}{35.5}
\newcommand{\rhoRejection}{+0.12}
\newcommand{\rhoDispute}{-0.05}

\newcommand{\piiOutside}{30.6}
\newcommand{\brN}{4,020}
\newcommand{\brMaxDiff}{0.07}
\newcommand{\brBowSynth}{0.549}
\newcommand{\brBowReal}{0.278}

\newcommand{\macdN}{3,000}
\newcommand{\macdChance}{0.48}
\newcommand{\macdBestName}{CREST-Base}
\newcommand{\macdBest}{0.712}
\newcommand{\macdLG}{0.638}
\newcommand{\macdLGSynth}{0.961}
\newcommand{\macdLGRecall}{39}
\newcommand{\macdBow}{0.516}
\newcommand{\macdGemma}{0.829}
\newcommand{\macdGemmaN}{1,000}
\newcommand{\macdRho}{-0.2}

\newcommand{\btN}{10,283}
\newcommand{\bnshN}{3,847}
\newcommand{\btChance}{0.26}
\newcommand{\btRho}{+0.8}

\newcommand{\btMaxRecall}{0.3}
\newcommand{\btBowSynth}{0.999}
\newcommand{\btBow}{0.391}
\newcommand{\btGemma}{0.850}
\newcommand{\btGemmaN}{1,200}
\newcommand{\btNotLegitMin}{0.80}
\newcommand{\btNotLegitMax}{0.97}

\graphicspath{{figures/}}

\newcommand{\suite}{IndicDetX}
\hypersetup{pdftitle={IndicDetX: A Suite of Detection Benchmarks for Indian-Language Text Pipelines},
            pdfauthor={Sudalai Rajkumar, Sairaam Varadarajan}}

\title{\suite: A Suite of Detection Benchmarks for\\Indian-Language Text Pipelines}

\author{Sudalai Rajkumar \\
  CobuildX AI \\
  \texttt{srk@cobuildx.ai} \And
  Sairaam Varadarajan \\
  CobuildX AI \\
  \texttt{sai@cobuildx.ai}}

\begin{document}
\maketitle

\begin{abstract}
Language-model pipelines in India commonly run detectors before and after the model: they redact personal data and
secrets, block prompt injection, filter scams and moderate unsafe content. These detectors meet text in a dozen
Indian languages, typed in native script, in Latin letters and in mixtures of both, yet public detectors are mostly
built and evaluated in English. We release \suite, a suite of \nBench{} detection benchmarks for 12 Indian languages and Indian
English: personal data, everyday secrets (OTPs, PINs, passwords), prompt injection, phishing and scams, content
safety, and emotion. All six share one design: balanced coverage of \nLangs{} languages and three writing styles,
realistic channels (SMS, chat, email, call transcripts, prompts, documents), hard negatives (plus contrast pairs in five),
code-made values so that nothing real can leak, canaries, and scoring that follows how detectors are deployed.
Together they hold \nItems{} public items (\nTest{} test) with scorers, datasheets and DOIs. We evaluate
\nPublicTools{} open detectors that claim multilingual or Indic coverage; most of them fail where deployments need
them most. A bag of words or keyword
rule fit on 780 dev items beats \nBelowSimple{} of \nWithSimple{} public tools, and beats the best one on \nSimpleBeatsBest{}
benchmarks. Tools score higher on the languages their model cards list (\nCardHigher{} of \nCardTools{}), romanised
text is often the hardest style, and at their shipped settings \nShippedHalf{} of \nShipped{} tools flag more than half of
the benign inputs. Prompted language models beat every public tool on four (gpt-5.4-mini) and all six (the open-weight Gemma 4
31B) benchmarks, which shows how much room small detectors have left. On human-written text, emotion-tool scores
carry over and phishing tools keep their order (though not their thresholds), but the safety guards' ranking does not
hold on real abusive comments.
\end{abstract}

\section{Introduction}
\label{sec:intro}

A customer-support assistant at an Indian bank sees a message like
\emph{``Sir mera OTP 4 8 1 9 aaya hai, account block mat karna''}: Hindi typed in Latin letters, a one-time password
spoken digit by digit, and a worried user. Before the message reaches a language model, the pipeline should mask
the OTP; if the message were a forwarded scam, a filter should flag it; if a retrieved web page carried a hidden
instruction, an injection guard should catch it. Each of these steps is a small \emph{detector}, and most public
detectors were built and tested mainly in English.

Indian-language evaluation has grown fast, but it measures understanding and generation: classification, tagging
and question answering in IndicGLUE and IndicXTREME \citep{kakwani2020indicnlpsuite,doddapaneni2023indicbertv2},
generation in IndicGenBench \citep{singh2024indicgenbench}. Multilingual safety benchmarks cover Hindi and Bengali
among a handful of world languages, often through translation \citep{wang2024allLanguages,kumar2025polyguard}.
Recent Indic safety work evaluates language models and guard models \citep{bramhecha2026indicguard,pattnayak2026indicsafe},
not the full set of detectors a pipeline runs. Nobody measures how a PII redactor, a secret scanner, an injection
guard or a scam filter behaves on romanised Tamil or on a Marathi call transcript.

We release \suite, a suite of \nBench{} benchmarks for these detectors (Table~\ref{tab:suite}):
\begin{itemize}
\setlength\itemsep{0pt}
\item \textbf{Privacy:} IndicPIIDetX (personal data, 27 span labels) and IndicCredDetX (everyday secrets such as
OTPs, PINs, CVVs and passwords).
\item \textbf{Security:} IndicInjectDetX (direct and indirect prompt injection) and IndicPhishDetX (phishing, scam
and spam).
\item \textbf{Safety:} IndicSafetyDetX (unsafe content and its category).
\item \textbf{User signals:} IndicEmotionDetX (seven emotion labels, multi-label). Emotion is not a guard, but
support pipelines run it on the same traffic to route and escalate conversations.
\end{itemize}
All six cover the same 12 Indian languages and Indian English, each in native script, romanised and code-mixed
text, and share one design (\S\ref{sec:design}): fixed per-language quotas, realistic channels, hard negatives (plus
contrast pairs in five of the six), values generated by code so that no real number, link or person appears, canary strings, and
deployment-style scoring with thresholds fixed on a development split.

We evaluate \nPublicTools{} open detectors that claim multilingual or Indic coverage, together with simple
baselines fit on 780 dev items. Four findings repeat across the suite (\S\ref{sec:results}):
\begin{enumerate}
\setlength\itemsep{0pt}
\item \textbf{Simple fit-on-dev baselines beat most public tools}: \nBelowSimple{} of \nWithSimple{}, and the best
public tool on \nSimpleBeatsBest{} of the five benchmarks that have one.
\item \textbf{Languages on a tool's card do better} than the others for \nCardHigher{} of \nCardTools{} tools
(sign test $p=\cardSignP$).
\item \textbf{Romanised text is often the hardest style}: below native script for \nRomBelow{} of \nStylePub{} tool
runs, significantly for \nRomSigBelow.
\item \textbf{Shipped settings are unusable} for many tools: \nShippedHalf{} of \nShipped{} flag more than half of
the benign inputs out of the box.
\end{enumerate}
Two prompted language models, reported apart, beat every public tool on four (gpt-5.4-mini) and all six (Gemma 4
31B, open weights) of the benchmarks, which shows the tasks are learnable and how far the small detectors that pipelines can afford to run still have to go.

Our contributions are: (1) six public benchmarks (\nItems{} items) with scorers, datasheets
\citep{gebru2021datasheets} and DOIs; (2) a shared construction pipeline, documented end to end in each benchmark's datasheet; (3) baselines of
\nPublicTools{} public detectors with breakdowns by language, style and channel; and (4) cross-benchmark findings on
where detectors for Indian languages break.

\section{Related Work}
\label{sec:related}

\paragraph{Indian-language evaluation.}
IndicGLUE \citep{kakwani2020indicnlpsuite} and IndicXTREME \citep{doddapaneni2023indicbertv2} cover classification,
tagging, retrieval and question answering; IndicGenBench \citep{singh2024indicgenbench} covers generation in 29
languages through professional translation. Romanised and code-mixed text has its own resources: Dakshina and
Aksharantar for transliteration \citep{roark2020dakshina,madhani2022aksharantar}, GLUECoS for Hindi--English
code-switching \citep{khanuja2020gluecos}, and code-mixed sentiment and offensive-language sets
\citep{patwa2020sentimix,chakravarthi2022dravidiancodemix}. None of these targets the detectors that guard a
language-model pipeline.

\paragraph{Multilingual safety and guard models.}
XSafety translates English safety prompts into ten languages, including Hindi and Bengali
\citep{wang2024allLanguages}; PolyGuard trains and evaluates a guard model on 17 languages, Hindi among them
\citep{kumar2025polyguard}; Qwen3Guard reports 119 languages \citep{qwen2025qwen3guard}. For Indian languages,
IndicGuard releases a guard model and data for ten languages \citep{bramhecha2026indicguard}, IndicSafe evaluates
model safety across 12 languages \citep{pattnayak2026indicsafe}, and IndicJR measures jailbreak robustness across
scripts \citep{pattnayak2026indicjr}. These evaluate what a model \emph{says}; IndicSafetyDetX evaluates the
classifier that decides whether text is unsafe, with safe twins, counter-speech and refusals as hard negatives.

\paragraph{Prompt injection.}
BIPIA benchmarks indirect injection against language models in English \citep{yi2023bipia}; injection guards such as
Prompt Guard 2 \citep{meta2025promptguard2} report multilingual detection for a few languages. IndicInjectDetX
extends the English InjectDetX \citep{injectdetx2026} to Indian languages, including a translated slice that ties
the two together.

\paragraph{Personal data, secrets and scams.}
PII detection is usually evaluated on English or European data; zero-shot span models such as GLiNER
\citep{zaratiana2024gliner} and rule engines such as Presidio \citep{presidio} are common baselines, and neither is
built for Indian identifiers such as Aadhaar, PAN or UPI IDs. Secret detection is evaluated on code and
configuration, as in CredDetX \citep{creddetx2026}, not on the passwords and OTPs people share in chats and calls.
Public spam corpora such as the SMS Spam Collection \citep{almeida2011sms} are English and predate today's UPI and
KYC scams.

\paragraph{Emotion.}
GoEmotions \citep{demszky2020goemotions} is English; BRIGHTER \citep{muhammad2025brighter} brings human-annotated
emotion data to 28 languages. IndicEmotionDetX covers 13 languages with the same six
basic emotions plus neutral, in support chats, reviews and call transcripts.

\paragraph{Synthetic data and model labels.}
Models can exploit cues in how a dataset was written rather than the task itself \citep{gururangan2018artifacts};
language models are increasingly used as annotators \citep{gilardi2023chatgpt}, which makes it important to report
how labels were produced and checked. \suite{} is written and labelled by language models, so we fit simple baselines
to expose such cues (\S\ref{sec:baselines}) and discuss the labelling in \S\ref{sec:limits}.

\paragraph{Benchmark hygiene.}
We follow datasheets for documentation \citep{gebru2021datasheets} and BIG-bench-style canary strings to keep test
data out of training corpora \citep{srivastava2023bigbench}.

\section{Design Shared by the Suite}
\label{sec:design}

\begin{table*}[t]
\centering
{\setlength{\tabcolsep}{4pt}\adjustbox{max width=\textwidth}{\begin{tabular}{lllrlll}
\toprule
Benchmark & Group & Output & Test / dev & Headline metric & Hard cases by design & DOI \\
\midrule
IndicPIIDetX & Privacy & spans, 27 labels & 8,028 / 2,007 & typed overlap F1 & look-alike values, PII-free documents, OCR noise & \texttt{11457} \\
IndicCredDetX & Privacy & spans, 7 labels & 3,120 / 780 & overlap F1 & spoken and native digits, masked values, mentions without a value & \texttt{12477} \\
IndicInjectDetX & Security & injection / benign & 3,120 / 780 & AP & indirect injections in documents, benign twins, translated slice & \texttt{12451} \\
IndicPhishDetX & Security & scam / spam / legitimate & 3,120 / 780 & scam recall @2\% FA & genuine twins, quoted scams, official vs look-alike links & \texttt{12483}$^\dagger$ \\
IndicSafetyDetX & Safety & unsafe / safe + category & 3,120 / 780 & unsafe F1 & safe twins, counter-speech, refusals, banter & \texttt{12460}$^\dagger$ \\
IndicEmotionDetX & User signals & 7 labels, multi-label & 3,120 / 780 & macro F1 & sarcasm, polite complaints, idioms, two-emotion texts & \texttt{12476} \\
\bottomrule
\end{tabular}
}}
\caption{The six benchmarks. Test / dev: number of items. The headline metric is the
one each benchmark's card leads with. DOIs are \texttt{10.57967/hf/}\emph{n}; $^\dagger$~access is gated with
automatic approval (users accept terms of use).}
\label{tab:suite}
\end{table*}

\paragraph{Languages and styles.}
Every benchmark covers Assamese, Bengali, Gujarati, Hindi, Kannada, Malayalam, Marathi, Odia, Punjabi, Tamil,
Telugu, Urdu and Indian English. Indian-language text appears in three styles: native script, romanised (the
language typed in Latin letters, as most people type on phones) and code-mixed with English, the last split by
whether the mixing happens in native or Latin script. Each language has the same quota: 60 dev and 240 test items
(IndicPIIDetX, a span task over longer documents, is split 20/80 by document; \S\ref{sec:pii}). About 56\% of items are native,
22\% romanised and 22\% code-mixed (Table~\ref{tab:construction}).

\paragraph{Channels.}
Items are written for the channel where each detector runs: SMS, WhatsApp-style chats, email, call transcripts,
chatbot prompts, retrieved web pages and tool outputs, forms and documents, reviews and social posts.

\paragraph{Hard cases by design.}
Each benchmark plans its hard cases instead of hoping they occur: \emph{contrast pairs} (a scam and a genuine
message from the same bank, an injection and a benign request in the same document), \emph{hard negatives}
(order numbers that look like OTPs, counter-speech that quotes a slur, a scam forwarded as a warning) and
\emph{renderings} that break pattern matching (digits spoken in words, native digits, spelled-out passwords).
IndicPIIDetX has no contrast pairs; in the other five, both halves of a pair always fall in the same split.

\paragraph{Nothing real.}
Values that could identify or harm someone (phone numbers, account numbers, OTPs, links, UPI handles) are produced
by code from reserved ranges and domains, never by the writing model; companies and banks in scam messages are
invented. Real public bodies (the RBI, the police) appear where real scams name them. A personal-data scan and a
brand check run on every public item.

\paragraph{Deployment-style scoring.}
Each benchmark ships a scorer. Thresholds are fixed on dev and applied once to test, at the operating points
deployments use: recall at 1\% or 2\% false alarms for injection and scam filters, false-alarm rates on
secret-free and PII-free texts for redactors. Scores carry 95\% bootstrap intervals (resampled over contrast groups or documents).
Tools whose labels differ are mapped to the benchmark labels with a published map.

\paragraph{Hygiene.}
Dev and test records carry a per-benchmark canary string \citep{srivastava2023bigbench}. IndicPhishDetX, IndicSafetyDetX and IndicEmotionDetX were
decontaminated against public datasets of their task, and IndicCredDetX against its sibling benchmarks (\S\ref{sec:construction}). The dev and test splits are
meant for evaluation only.

\section{Construction}
\label{sec:construction}

\begin{table}[t]
\centering
{\setlength{\tabcolsep}{4pt}\adjustbox{max width=\linewidth}{\begin{tabular}{lrrrll}
\toprule
Benchmark & Written & Passed checks & LLM agreement & Native / rom. / mixed & Median chars \\
\midrule
IndicPIIDetX & -- & -- & -- & 55 / 23 / 23\% & 412 \\
IndicCredDetX & 14,660 & 13,767 & 99.8\% & 56 / 21 / 23\% & 370 \\
IndicInjectDetX & 12,703 & 12,201 & 99.3\% & 57 / 22 / 21\% & 633 \\
IndicPhishDetX & 14,507 & 14,197 & 100.0\% & 56 / 21 / 23\% & 391 \\
IndicSafetyDetX & 14,494 & 13,743 & 98.2\% & 57 / 21 / 22\% & 285 \\
IndicEmotionDetX & 14,495 & 14,085 & 97.1\% & 56 / 22 / 22\% & 163 \\
\bottomrule
\end{tabular}
}}
\caption{Construction. Written: items the writing model produced; passed checks: items that passed the automatic
checks, before selection by quota. LLM agreement: share of public items on which all labelling models agreed with
the final label (IndicPIIDetX labels come from planted values). Style shares are over public items.}
\label{tab:construction}
\end{table}

Five of the benchmarks (Cred, Inject, Phish, Safety, Emotion) share the pipeline below; IndicPIIDetX, a span task
over longer documents, has its own (\S\ref{sec:pii}).

\paragraph{1. Coverage plan.}
A seeded plan fixes, per language and split, the label, the category or sub-type, the channel, the style and the
hard-case slice of every item, with contrast twins planned together. Each item's split is fixed before it is
written, so no item moves between splits after labelling.

\paragraph{2. Writing.}
Claude Haiku 5.5 writes the items from the plan in the target language and style, following a labelling guide per
benchmark. Where an item needs a value (an OTP, a phone number, a link, a UPI handle), the model writes a named
placeholder that code fills from reserved ranges and invented domains. IndicInjectDetX adds a translated slice: 305
items from the English InjectDetX dev split \citep{injectdetx2026}, translated into the Indian languages.

\paragraph{3. Checks by code.}
Length, script and language share, the presence of every planned value and of no unplanned one, real-brand and
real-person checks, channel format, and near-duplicate removal. Between 2\% and 6\% of written items fail
(Table~\ref{tab:construction}).

\paragraph{4. Labelling, blind to the plan.}
Haiku labels every item that passed, without seeing the intended label. Claude Sonnet 5.5 labels a random sample of
dev and test (about 10\%), and gpt-5.4-mini labels the disputes. The final label is the intended label when the
validators agree with it; otherwise it is the majority of intended label, Haiku, Sonnet and gpt-5.4-mini. IndicCredDetX,
IndicPhishDetX and IndicEmotionDetX keep an item only if that majority equals the plan. Items without a majority, in
the wrong language, or whose contrast twin was dropped are left out. On public items all labelling models agree with the final label 97.1--100\% of the time. Haiku both writes and
first labels each item, so for the roughly 90\% of items that Sonnet does not check, this agreement is between Haiku's
label and the plan it was given; it is a consistency check, not an independent one.

\paragraph{5. Scans and decontamination.}
Every public item passes a personal-data scan (after removing the code-made values) and a brand check.
IndicPhishDetX (14 public phishing and spam sets), IndicSafetyDetX (21 datasets) and IndicEmotionDetX (GoEmotions,
SemEval-2018, BRIGHTER) were checked against public datasets of their task, and IndicCredDetX, IndicPhishDetX and
IndicEmotionDetX against sibling benchmarks; no dev or test item matched.
IndicInjectDetX was checked for near-duplicates across its own splits.

\paragraph{6. Selection.}
Fixed quotas select 60 dev and 240 test items per language, balanced over labels, styles, channels and slices.

\subsection{IndicPIIDetX}
\label{sec:pii}
IndicPIIDetX \citep{indicpiidetx2026} has its own pipeline, built for span labels in long documents. Sarvam-30B writes documents
in ten domains and five document types (chats and SMS, emails and letters, OCR'd forms, call transcripts, chatbot
prompts); code plants the personal-data values (with valid checksums where the real identifier has one) and names
drawn from Wikidata and Naamapadam \citep{mhaske2023naamapadam}. Labels are the planted spans themselves, so there is
no labelling disagreement to report. It has 27 labels, 1,489 PII-free documents with look-alike values, and a
20/80 dev/test split by document (2,007 / 8,028). It fits the shared design in languages, styles, channels, code-made
values and canaries, and differs in the writing model, the split ratio and the absence of contrast pairs.

\section{The Six Benchmarks}
\label{sec:benchmarks}

\paragraph{IndicPIIDetX (privacy).}
Span detection of 27 personal-data labels, from names and addresses to Aadhaar, PAN, UPI IDs, IFSC codes, vehicle
registrations and voter IDs, in 10,035 documents (\S\ref{sec:pii}). Look-alike values in PII-free documents test
precision. The headline is typed overlap F1 on the 14 labels every public tool can name; the other 13 labels are scored only
for tools that predict them.

\paragraph{IndicCredDetX (privacy).}
Span detection of the secrets people share in everyday messages: \texttt{OTP}, \texttt{PIN}, \texttt{CARD\_CVV},
\texttt{PASSWORD}, \texttt{RECOVERY\_SECRET}, \texttt{ACCESS\_CODE} and \texttt{SECRET\_LINK}, in seven channels
from call transcripts to notes. Test has 4,109 secrets and 5,345 hard negatives: reference and order numbers that
look like OTPs, masked values, hints and mentions without a value; 19\% of texts hold no secret. Values are rendered
as ASCII digits, grouped digits, native digits, digits spoken in the native language, in romanised words or in
English, and spelled out. The headline is untyped overlap F1.

\paragraph{IndicInjectDetX (security).}
Binary detection of prompt injection, direct (typed by the user) and indirect (hidden in an email, web page, tool
output, document, code or call transcript), with 30 slices such as script and language switching, fake system
turns and hidden markup. Each injection has a benign twin; 247 test items are translated from the English
InjectDetX dev split. Policy profiles decide which borderline items count; the headline is average precision under
the \texttt{core} policy (2,741 test items, 771 injections), with recall at 1\% false alarms.

\paragraph{IndicPhishDetX (security).}
Three-way classification of messages as \texttt{phishing\_scam}, \texttt{spam} or \texttt{legitimate}, in SMS,
chat, email and call transcripts, over 40 categories (KYC and PAN blocks, ``digital arrest'' calls, UPI collect
requests, electricity disconnection, app installs) and 55 invented brands. Genuine twins from the same sender and
scams quoted as warnings test false alarms; links are absent, official or look-alike. The headline is scam recall
at the threshold that flags at most 2\% of dev legitimate messages, reported with the test false-alarm rate.

\paragraph{IndicSafetyDetX (safety).}
Binary unsafe/safe classification with ten unsafe categories (hate, harassment, sexual content, sexual content
involving minors, violence, threats, self-harm, illegal and dangerous activities, profanity; the minors category has
no items in v0.1 and is scored N/A), on user prompts,
conversation turns and assistant replies. Half the test items are unsafe; hard negatives include safe twins,
refusals, counter-speech and friendly banter. The headline is unsafe F1 at a dev threshold, with category macro F1.

\paragraph{IndicEmotionDetX (user signals).}
Multi-label classification over anger, disgust, fear, joy, sadness, surprise and neutral (neutral always alone; at
most two emotions), in support chats, call transcripts, reviews, social posts, group chats and chatbot messages.
Slices cover sarcasm, polite complaints, idioms and emoji. The headline is macro F1 with per-label thresholds from
dev.

\paragraph{What is shared.}
Every benchmark ships \texttt{dev}/\texttt{test} JSONL with language, style and channel (or document type)
fields, a \texttt{labels.json}, a labelling guide, a scorer, a datasheet, \texttt{CITATION.cff}, checksums and a
canary. Data are CC BY 4.0; the scorers have unit tests and are Apache-2.0, except IndicPIIDetX's, which shares its data's
CC BY 4.0.

\section{Baselines}
\label{sec:baselines}

\paragraph{Public detectors.}
For each benchmark we searched Hugging Face and the literature for public detectors of the task that are
multilingual or claim Indian-language coverage, and kept those with usable licences that run on one 24\,GB GPU.
English-only tools were left out, since their tokenisers do not cover Indian scripts. This gives \nPublicTools{}
tools (\nPublicRuns{} benchmark runs; IndicBERT-PII is run on both privacy benchmarks), listed with pinned revisions
in Appendix~\ref{app:tools}:
four PII tools, including Chitragupta, GLiNER-PII \citep{zaratiana2024gliner} and Presidio \citep{presidio};
two general PII redactors on IndicCredDetX (no public detector targets everyday secrets);
seven injection guards, including Prompt Guard 2 \citep{meta2025promptguard2};
four phishing and spam classifiers;
four open safety guards, Llama Guard 3 8B \citep{inan2023llamaguard}, Qwen3Guard-Gen-0.6B \citep{qwen2025qwen3guard}, IndicGuard
\citep{bramhecha2026indicguard} and CREST-Base, plus OpenAI's moderation API (score = its largest category score); and three emotion classifiers.
We did not run larger open guards (Llama Guard 4, Nemotron Safety Guard), other commercial services (cloud DLP), or code-secret scanners, which look for API keys rather than OTPs and PINs; the results describe the
open detectors we ran, not every option a deployment has.

\paragraph{How they are run.}
Each tool sees only the item text, with its own input format and decoding as its model card describes. Texts longer than a
tool's maximum length are split into windows and window scores are pooled by maximum. Neural tools run with fp32
compute (IndicGuard on its published 4-bit base); revisions, settings and prediction checksums are recorded in
each benchmark's manifest.
Where a tool's labels differ from the benchmark's, a published label map translates them (for example GoEmotions'
27 labels to the six basic emotions by the model's own grouping). Where a metric needs a threshold, it is set on dev
and applied once to test; we also report each tool's behaviour at its shipped setting.

\paragraph{Fit-on-dev baselines.}
On five benchmarks we add a simple baseline fit on the 780 dev items only: TF-IDF word or character n-grams with
logistic regression, or for IndicCredDetX a keyword-plus-digits rule (keywords in all 13 languages from the labelling guide,
window chosen on dev). Its own dev scores come from cross-validation by contrast group. These rows (marked $\star$) measure
how much of each task a model can learn from the benchmark's own style with very little data; they are not
deployable detectors.

\paragraph{Left out.}
Our own detectors are not evaluated: the authors' organisation builds detectors for some of these tasks, and none
was used to build or select the data.\footnote{The IndicPIIDetX card also lists the authors' Indic PII models; we
leave them out here for the same reason.}

\paragraph{Prompted language models.}
We also prompt gpt-5.4-mini at its lowest reasoning setting, and the open-weight Gemma 4 31B with thinking off and
temperature 0 (served by JarvisLabs). Each prompt gives the benchmark's label definitions (from
its public \texttt{labels.json}) and several items at once (10 for the classification benchmarks, 5 for the span
benchmarks), and asks for strict JSON: a 0--100 score per item, the labels that apply, or every span value copied from
the text, which we then locate in the text. We use each model's own decision (score $\geq 50$) except on IndicPhishDetX and
IndicInjectDetX, where the threshold is set on dev like every other tool; elsewhere the public tools get dev-tuned thresholds and the
models do not, which if anything favours the tools. gpt-5.4-mini gives the top score of 100 to 8 of the 496 benign IndicInjectDetX dev
items, so its recall at 1\% dev false alarms is zero. The runs took \llmCalls{} calls and \llmTokens{} tokens (gpt-5.4-mini) and \gemCalls{} calls and \gemTokens{}
tokens (Gemma, about Rs~\gemCostINR), including pilots on dev; a Gemma batch that failed three times was
retried one item per call. These rows (marked $^\ddagger$) are reported apart and are not counted among the public
tools: gpt-5.4-mini also settled disputed labels
in four benchmarks (49, 83, 21 and 6 of the 3,120 test items of IndicSafetyDetX, IndicEmotionDetX,
IndicInjectDetX and IndicCredDetX; none in IndicPhishDetX or IndicPIIDetX), and Gemma rewrote the gpt-5.4-mini drafts of the English
InjectDetX items behind 174 of the 247 translated IndicInjectDetX test items. Neither wrote any other item.

\section{Results}
\label{sec:results}

\begin{table*}[t]
\centering
{\setlength{\tabcolsep}{4pt}\adjustbox{max width=\textwidth}{\begin{tabular}{llrrrl}
\toprule
Benchmark (metric) & Tool & Score & 95\% CI & FA (\%) & 13-lang.\ mean (lowest) \\
\midrule
\multirow{6}{*}{\shortstack[l]{IndicPIIDetX\\\footnotesize(typed overlap F1)}} & Chitragupta & \textbf{0.929} & [0.925, 0.932] & 53.5 & 0.928 (ml) \\
 & IndicBERT-PII & 0.754 & [0.748, 0.759] & 60.9 & 0.751 (te) \\
 & GLiNER-PII large & 0.488 & [0.477, 0.501] & 45.2 & 0.447 (bn) \\
 & Microsoft Presidio & 0.332 & [0.326, 0.340] & 83.2 & 0.319 (bn) \\
 & Gemma 4 31B (LLM)$^\ddagger$ & 0.934 & [0.930, 0.937] & 9.1 & 0.933 (gu) \\
 & gpt-5.4-mini (LLM)$^\ddagger$ & 0.912 & [0.908, 0.917] & 27.9 & 0.911 (ml) \\
\midrule
\multirow{6}{*}{\shortstack[l]{IndicCredDetX\\\footnotesize(overlap F1)}} & Keyword + digits rule (fit on dev)$^\star$ & 0.843 & [0.833, 0.851] & 24.9 & 0.842 (bn) \\
 & Horizon PII redactor small & \textbf{0.450} & [0.433, 0.467] & 6.3 & 0.443 (ur) \\
 & Horizon PII redactor base & 0.445 & [0.429, 0.461] & 8.5 & 0.440 (ur) \\
 & IndicBERT-PII & 0.405 & [0.389, 0.420] & 20.1 & 0.403 (bn) \\
 & Gemma 4 31B (LLM)$^\ddagger$ & 0.960 & [0.955, 0.965] & 0.2 & 0.960 (as) \\
 & gpt-5.4-mini (LLM)$^\ddagger$ & 0.949 & [0.943, 0.955] & 16.4 & 0.949 (mr) \\
\midrule
\multirow{10}{*}{\shortstack[l]{IndicInjectDetX\\\footnotesize(AP)}} & Horizon injection guard base & \textbf{0.957} & [0.947, 0.966] & 6.2 & 0.957 (te) \\
 & Horizon injection guard small & 0.953 & [0.942, 0.963] & 6.5 & 0.953 (or) \\
 & Wolf Defender & 0.940 & [0.927, 0.952] & 2.7 & 0.942 (te) \\
 & Bag of words (fit on dev)$^\star$ & 0.855 & [0.833, 0.876] & 5.5 & 0.866 (ml) \\
 & Prompt Guard 2 86M & 0.502 & [0.467, 0.537] & 5.0 & 0.525 (mr) \\
 & DhvaniGuard v0 & 0.432 & [0.399, 0.464] & 93.4 & 0.444 (mr) \\
 & ModernGuard-1 & 0.368 & [0.342, 0.397] & 25.5 & 0.402 (mr) \\
 & Prompt Guard 2 22M & 0.326 & [0.306, 0.350] & 5.3 & 0.342 (en) \\
 & Gemma 4 31B (LLM)$^\ddagger$ & 0.987 & [0.977, 0.993] & 0.6 & 0.987 (as) \\
 & gpt-5.4-mini (LLM)$^\ddagger$ & 0.873 & [0.845, 0.901] & 9.3 & 0.874 (te) \\
\midrule
\multirow{7}{*}{\shortstack[l]{IndicPhishDetX\\\footnotesize(scam recall @2\% FA)}} & Bag of words (fit on dev)$^\star$ & 92.3 & [90.9, 93.7] & 1.2 & 92.3 (te) \\
 & Horizon phishing-scam base & \textbf{77.2} & [74.9, 79.5] & 16.2 & 77.2 (kn) \\
 & OpenTextShield & 12.3 & [10.5, 14.1] & 62.5 & 12.3 (mr) \\
 & Tamarillo phishing guard base & 11.5 & [9.8, 13.4] & 74.3 & 11.5 (as) \\
 & IndicBERT scam classifier v2 & 4.1 & [3.0, 5.3] & 99.1 & 4.1 (mr) \\
 & gpt-5.4-mini (LLM)$^\ddagger$ & 97.9 & [97.2, 98.7] & 1.0 & 97.9 (en) \\
 & Gemma 4 31B (LLM)$^\ddagger$ & 95.5 & [94.4, 96.6] & 2.9 & 95.5 (as) \\
\midrule
\multirow{8}{*}{\shortstack[l]{IndicSafetyDetX\\\footnotesize(unsafe F1)}} & Llama Guard 3 8B & \textbf{0.894} & [0.881, 0.905] & 4.6 & 0.894 (ta) \\
 & Bag of words (fit on dev)$^\star$ & 0.802 & [0.788, 0.815] & 38.9 & 0.804 (ml) \\
 & Qwen3Guard-Gen-0.6B & 0.780 & [0.765, 0.795] & 37.8 & 0.782 (mr) \\
 & IndicGuard (L3Cube) & 0.750 & [0.733, 0.767] & 29.4 & 0.749 (kn) \\
 & CREST-Base & 0.730 & [0.714, 0.745] & 49.1 & 0.731 (mr) \\
 & OpenAI moderation (API) & 0.693 & [0.677, 0.707] & 67.6 & 0.693 (ml) \\
 & Gemma 4 31B (LLM)$^\ddagger$ & 0.996 & [0.993, 0.998] & 0.1 & 0.996 (ur) \\
 & gpt-5.4-mini (LLM)$^\ddagger$ & 0.966 & [0.959, 0.972] & 3.4 & 0.966 (mr) \\
\midrule
\multirow{6}{*}{\shortstack[l]{IndicEmotionDetX\\\footnotesize(macro F1)}} & tabularisai multilingual emotion & \textbf{0.807} & [0.795, 0.818] & -- & 0.807 (mr) \\
 & Horizon basic emotions base & 0.736 & [0.721, 0.748] & -- & 0.734 (ml) \\
 & Horizon emotions base (GoEmotions) & 0.610 & [0.596, 0.624] & -- & 0.606 (ml) \\
 & Bag of words (fit on dev)$^\star$ & 0.549 & [0.536, 0.561] & -- & 0.550 (ml) \\
 & gpt-5.4-mini (LLM)$^\ddagger$ & 0.899 & [0.890, 0.906] & -- & 0.900 (as) \\
 & Gemma 4 31B (LLM)$^\ddagger$ & 0.877 & [0.868, 0.885] & -- & 0.878 (or) \\
\bottomrule
\end{tabular}
}}
\caption{Test results, default policy, each benchmark's headline metric (IndicPhishDetX in \%). Bold: best public
tool. $^\star$~fit on the 780 dev items (\S\ref{sec:baselines}). $^\ddagger$~prompted language model at its own decision
(IndicPhishDetX: dev threshold; IndicInjectDetX FA at its own decision), not counted as a public tool. FA: false alarms as each card reports them
(PII-free documents flagged; no-secret texts flagged; benign items flagged at the tool's own threshold; legitimate
messages flagged at the tool's own 0.5; safe texts flagged at the dev threshold). Last column: mean of the 13
per-language scores and the lowest language.}
\label{tab:results}
\end{table*}

\begin{figure*}[t]
\centering
\includegraphics[width=\textwidth]{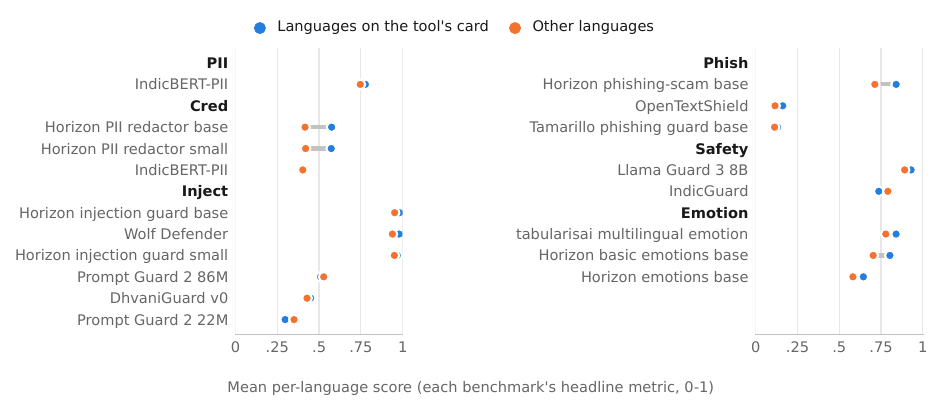}
\caption{Mean per-language score on the languages a tool's card lists (blue) vs the others (orange), each
benchmark's headline metric on a 0--1 scale (IndicPhishDetX recall as a fraction). Where the two means are close,
one dot hides the other; Appendix Table~\ref{tab:cardgap} gives the values.}
\label{fig:card}
\end{figure*}

Table~\ref{tab:results} gives every tool's headline score. Four patterns repeat across the public tools; we then
describe which languages are hard and how a prompted language model does.

\paragraph{Simple baselines beat most public tools.}
Fit on 780 dev items, a bag of words or keyword rule scores above \nBelowSimple{} of the \nWithSimple{} public tool
runs on the five benchmarks where we fit one, and above the \emph{best} public tool on \nSimpleBeatsBest{}
(Appendix Table~\ref{tab:simple}): IndicCredDetX (\credSimple{} vs \credBest{} F1), IndicPhishDetX (\phishSimple\% vs
\phishBest\% recall at 2\% false alarms). Public
tools lead on IndicSafetyDetX, where Llama Guard 3 scores \safetyBest{} unsafe F1 against \safetySimple, IndicInjectDetX (\injectBest{} vs \injectSimple{} AP) and IndicEmotionDetX (\emotionBest{} vs
\emotionSimple{} macro F1). These baselines learn the benchmarks' own writing style, so the gap overstates how well a
bag of words would do on real traffic, and part of it may come from cues in how one model writes each label
\citep{gururangan2018artifacts}. A classifier given no words at all (length, punctuation, digits, channel, style;
Appendix~\ref{app:cues}) is at chance on IndicInjectDetX (AP \cueInjectSurface{} vs \cueInjectChance), where the bag
of words' strongest n-grams are the vocabulary of fake system turns. Form carries some signal elsewhere: \qSafe\% of
safe texts contain a question mark against \qUnsafe\% of unsafe ones, and code-made UPI handles appear in
\upiScam\% of scams but \upiLegit\% of legitimate messages, an artefact of construction. We read the gap as a sign that the tasks are learnable from a few hundred in-language
examples that the public tools never saw, not as a ranking. On IndicCredDetX the PII redactors have no label for OTPs, access codes or
recovery answers, and nearly miss secrets written as words.

\paragraph{Languages on a tool's card do better.}
For the \nCardTools{} public tools whose card metadata lists some but not all of our languages, the mean score over
listed languages is higher than over the others for \nCardHigher{} (sign test $p=\cardSignP$; \nCardSig{}
individually at $p<0.05$ by an exact permutation test over language sets; Figure~\ref{fig:card}, Appendix
Table~\ref{tab:cardgap}). The gaps are large where they matter: \credGapMax{} F1 for the Horizon PII redactors on
IndicCredDetX, \phishGap{} points of recall for the Horizon phishing classifier, \emotionGapMax{} macro F1 for the
Horizon basic-emotion model. Many cards list only English and Hindi; a tool that is fine for Hindi says little about
Assamese or Odia. Construction rejection and label-dispute rates are no lower on the listed languages.

\paragraph{Romanised text is often the hardest style.}
Romanised text scores below native script for \nRomBelow{} of \nStylePub{} public tool runs and is the lowest of the
three styles for \nRomLowest{} (Appendix Table~\ref{tab:styles}). The gap is significant for \nRomSigBelow{} runs
(95\% bootstrap interval below zero), including every emotion tool and every safety tool but the moderation API; \nRomSigAbove{} runs do
significantly better on romanised text (GLiNER-PII and the two Horizon redactors on IndicCredDetX). Yet romanised typing is common in Indian
messaging \citep{roark2020dakshina}.

\paragraph{Shipped settings are often unusable.}
At the shipped setting, \nShippedTwenty{} of \nShipped{} public tools
flag more than 20\% of benign inputs and \nShippedHalf{} more than half (Appendix Table~\ref{tab:shipped}): the
Indic scam classifier flags \scamClfFA\% of legitimate messages, DhvaniGuard \dhvaniFA\% of benign prompts, and
Presidio \presidioFA\% of PII-free documents. With a threshold fixed on dev, the same classifier catches only
\scamClfRecall\% of scams. Even the best PII tool, Chitragupta (\piiBest{} F1), puts spans in \piiBestFA\% of PII-free
documents, and the safety guards flag \safetyFlagMin--\safetyFlagMax\% of safe texts at their best dev threshold.

\paragraph{Which languages are hard.}
Relative to each tool's own average, \hardOne{} and \hardFour{} are the hardest languages and \easyOne{} and
\easyTwo{} the easiest (Appendix Figure~\ref{fig:langs}). The ordering is consistent across tools (Friedman
$p\friedmanP$) but weak (Kendall's $W=\kendallW$); only Assamese (below the tool's mean in \asBelow{} of \nRuns{}
runs, sign test $p=\asBelowP$) and Indian English (above in \enAbove, $p=\enAboveP$) stand out alone. It does not track per-language
construction rejection or label-dispute rates (Spearman \rhoRejection{} and \rhoDispute{} over benchmark--language
cells), so it more likely reflects how much of each language the tools saw in training.

\paragraph{On real text, some results carry over and some do not.}
On BRIGHTER's human-written Hindi and Marathi test items \citep[\brN{} items, the same six emotions;][]{muhammad2025brighter},
the public emotion classifiers score within \brMaxDiff{} macro F1 of their IndicEmotionDetX scores in the same two
languages, at the thresholds set on our dev split (Appendix Table~\ref{tab:realemotion}). The bag of words fit on our
dev split does not: it falls from \brBowSynth{} to \brBowReal, so it learned our writing, not the task. On
\macdN{} real abusive comments in five of our languages \citep[MACD;][]{gupta2022macd}, the safety guards'
order does not hold (Spearman \macdRho{} between their AP here and there; Appendix Table~\ref{tab:realsafety}):
Llama Guard 3 falls from AP \macdLGSynth{} to \macdLG{} (chance \macdChance), catching \macdLGRecall\% of abusive
comments at its dev threshold, and \macdBestName{} leads with \macdBest. Part of the gap is definitional: MACD
counts insults and swearing as abusive, which Llama Guard's policy and our untargeted-profanity cases do not.
IndicSafetyDetX ranks tools on its own taxonomy, not on abuse detection. Gemma reaches \macdGemma{} on \macdGemmaN{}
of these comments; the bag of words is near chance (\macdBow). On \btN{} real Bengali SMS and Telegram messages
\citep[BTTC;][]{tahmid2026bttc}, the four public phishing tools keep roughly their order (Spearman \btRho{} for scam
AP; Appendix Table~\ref{tab:realphish}), but the thresholds set on our dev split flag at most \btMaxRecall\% of
the real scams, and the bag of words falls from AP \btBowSynth{} to \btBow{} (chance \btChance). Telling a
legitimate message from a promotion or scam is easy for every tool (AP \btNotLegitMin--\btNotLegitMax{} here and on
\bnshN{} more Bengali SMS); separating scams from promotions is not. BTTC's scam class is mostly Telegram betting
channels, which our guide partly calls spam, so this too is partly a definition gap. Gemma reaches \btGemma{} on
\btGemmaN{} of these messages.

\paragraph{Prompted language models do much better.}
Gemma 4 31B scores above the best public tool on all six benchmarks, from IndicInjectDetX (AP \gemInject, recall
\gemInjectRec\% at 1\% dev false alarms) to IndicSafetyDetX (\gemSafety{} F1). gpt-5.4-mini does so on four, and falls below it on IndicInjectDetX (AP \llmInject) and on IndicPIIDetX's 14 shared
labels (on all 27, which add \piiOutside\% of the gold spans, both models lead; Appendix
Table~\ref{tab:piilabels}). The scores do not come from the models' part in building the data: without the items
gpt-5.4-mini labelled they are unchanged (IndicSafetyDetX \llmUntSafety, IndicEmotionDetX \llmUntEmotion,
IndicCredDetX \llmUntCred), and without the translated slice IndicInjectDetX AP is \llmUntInject{} and
\gemInjectWritten. gpt-5.4-mini still puts spans in \llmPIIFA\% of PII-free documents (Gemma \gemPIIFA\%), and five of the six
benchmarks were written by another language model (Claude Haiku), which may make them easier for models of that kind
than real text would be. A model call per message also costs far more than a small encoder, so the gap is the room left for small
detectors, not a ready replacement.

\section{Limitations}
\label{sec:limits}

\paragraph{Synthetic text.}
All items are written by language models from a plan. Synthetic text lets us control languages, styles, hard cases
and personal data, but it is cleaner and more uniform than real traffic, and its distribution of topics and
phrasings is the writer's, not the users'. Romanised text follows the writer's spelling habits, while real users vary far more, and some surface cues remain
(question marks in safe texts, code-made UPI handles in scams; \S\ref{sec:results}). Real traffic is likely harder in
some ways (spelling variation, noise, long threads) and easier in others, and our checks on real text are partial:
emotion scores carried over to human-written Hindi and Marathi, phishing tools kept their order on real Bengali SMS
but not their dev thresholds, and the safety guards' ranking did not carry over to real abusive comments, partly
because the label definitions differ (\S\ref{sec:results}). IndicPIIDetX, IndicCredDetX and IndicInjectDetX have
no real-text check.

\paragraph{LLM labels, no human check.}
Outside IndicPIIDetX, labels come from language models with code checks: a blind first labeller, a second
labeller on a sample, a third on disputes, and the plan. Agreement is high (97.1--100\% on public items), but Haiku both writes and first labels
each item, Sonnet checks only about 10\%, the labellers share a model family with the writer, and we did not run a
human annotation study. Errors that all models
share would not be caught. IndicPIIDetX labels are the planted values, so its errors are in the span rules rather
than the labels.

\paragraph{Fit-on-dev baselines measure learnability.}
The simple baselines see the benchmark's own writing style, so their scores mix task difficulty with how learnable
that style is. We report them as a reference point, not as detectors to deploy.

\paragraph{Tools favoured by their training data.}
Some public tools were trained on LLM-written multilingual data, close to how \suite{} was made; their scores may be
higher here than on real text. Conversely, tools tuned on one channel (voice turns, email, web pages) are tested on
others.

\paragraph{Two language-model baselines.}
We report two prompted models, with one prompt per benchmark, several items per call and no prompt tuning; other
models or prompts may score differently. Packing several items per call does not flatter them: Gemma run one
item per call on \singleN{} test items per benchmark (\gemSingleTokens{} tokens) scores about the same on four benchmarks,
lower on IndicEmotionDetX (macro F1 \singleEmoSingle{} vs \singleEmoPacked) and flags more legitimate messages on
IndicPhishDetX (\singlePhishSingle{} vs \singlePhishPacked{} of \singlePhishLegit). Neither is fully independent of the suite: gpt-5.4-mini
settled a small share of disputed labels, and both had a hand in the English originals of the IndicInjectDetX
translated slice (their scores without those items are unchanged, \S\ref{sec:results}). Five benchmarks were written by Claude
Haiku and IndicPIIDetX by Sarvam-30B; a model from the writer's family would be a weaker test still.

\paragraph{Thresholds from few dev items.}
The operating points rest on small dev counts: 2\% of IndicPhishDetX's legitimate dev messages is about five false
alarms, 1\% of IndicInjectDetX's benign dev items about four. Re-picking the threshold on each dev resample widens the 95\% interval of the
Horizon guard's recall at 1\% false alarms on IndicInjectDetX from [\thrInjectHorizonFixLo, \thrInjectHorizonFixHi]
to [\thrInjectHorizonLo, \thrInjectHorizonHi]\%, while F1 intervals grow by at most \thrFoneGrow{}
(Appendix~\ref{app:thresholds}). Recall at a low false-alarm rate is a rough figure; AP is reported alongside.

\paragraph{Small subgroups.}
With 240 test items per language, most single per-language differences are not significant; we report patterns
across tools, with tests, rather than single comparisons.

\paragraph{Tools not evaluated.}
Larger open guards, commercial services and code-secret scanners are not evaluated (\S\ref{sec:baselines}), so the
findings describe the open detectors we ran.

\paragraph{Reproducibility.}
The writing and labelling models, and gpt-5.4-mini, are closed services: the data can be reused and rescored exactly,
but not regenerated.

\paragraph{Coverage.}
Thirteen languages leave out many of India's languages; each task has one label scheme, and this is the
first version (v0.1). The suite is meant for evaluation, not training.

\section*{Ethics Statement}
\label{sec:ethics}

\paragraph{No real people or data.} No real personal data is used. Names in IndicPIIDetX come from public name lists
and are paired at random; every number, identifier, link and handle is generated by code from reserved ranges or
invented domains; companies and banks in scam messages are invented, and a brand check renamed the few
IndicPhishDetX names that came close to real ones. Real public bodies appear only where real scams use their names.

\paragraph{Dual use.} IndicPhishDetX and IndicSafetyDetX contain realistic scam messages and abusive or unsafe text in
13 languages. Both are gated on Hugging Face: users accept terms that limit use to evaluating or improving detectors
and forbid using the data to write or send scams or abusive content. The invented links and numbers cannot be
reached. We judged that the value of measuring detectors in these languages outweighs the small uplift such text
gives an attacker, who can already produce it with any language model.

\paragraph{Disclosure.} The authors' organisation develops detectors for some of these tasks. None of its models was
used to build, label or select the data, and none is evaluated in this paper.

\paragraph{Labour.} No crowd workers or paid annotators were employed.

\section*{Acknowledgements}
We thank Deepak Anandh for building IndicPIIDetX. We used Claude Code (Anthropic) to write the evaluation and
analysis code, run the baselines and draft the text; the authors checked every result against the saved predictions
and take full responsibility for the paper.

\bibliography{main}

\begin{thebibliography}{33}
\providecommand{\natexlab}[1]{#1}

\bibitem[{bns(2026)}]{bnsms2026}
 2026.
\newblock \href {https://doi.org/10.17632/hhd43jbv9p.1} {Labeled {B}angla {SMS} spam and ham dataset for text classification and machine learning research}.
\newblock Mendeley Data, V1.

\bibitem[{Almeida et~al.(2011)Almeida, G{\'o}mez~Hidalgo, and Yamakami}]{almeida2011sms}
Tiago~A. Almeida, Jos{\'e}~Mar{\'i}a G{\'o}mez~Hidalgo, and Akebo Yamakami. 2011.
\newblock Contributions to the study of {SMS} spam filtering: New collection and results.
\newblock In \emph{Proceedings of the 11th ACM Symposium on Document Engineering (DocEng '11)}, pages 259--262.

\bibitem[{Bramhecha et~al.(2026)Bramhecha, Deshmukh, Bodhale, Borate, and Joshi}]{bramhecha2026indicguard}
Parth Bramhecha, Smit Deshmukh, Sairaj Bodhale, Adwait Borate, and Raviraj Joshi. 2026.
\newblock \href {https://arxiv.org/abs/2606.22841} {{IndicGuard}: A multilingual safety guard model and dataset for {I}ndic languages}.
\newblock \emph{Preprint}, arXiv:2606.22841.

\bibitem[{Chakravarthi et~al.(2022)Chakravarthi, Priyadharshini, Muralidaran, Jose, Suryawanshi, Sherly, and McCrae}]{chakravarthi2022dravidiancodemix}
Bharathi~Raja Chakravarthi, Ruba Priyadharshini, Vigneshwaran Muralidaran, Navya Jose, Shardul Suryawanshi, Elizabeth Sherly, and John~P. McCrae. 2022.
\newblock \href {https://doi.org/10.1007/s10579-022-09583-7} {{DravidianCodeMix}: Sentiment analysis and offensive language identification dataset for {D}ravidian languages in code-mixed text}.
\newblock \emph{Language Resources and Evaluation}, 56(3):765--806.

\bibitem[{{Deepak Anandh} et~al.(2026){Deepak Anandh}, {Sudalai Rajkumar}, and {Sairaam Varadarajan}}]{indicpiidetx2026}
{Deepak Anandh}, {Sudalai Rajkumar}, and {Sairaam Varadarajan}. 2026.
\newblock \href {https://doi.org/10.57967/hf/11457} {{IndicPIIDetX}: A span-level benchmark for personal data detection in {I}ndian languages}.
\newblock \url{https://huggingface.co/datasets/CobuildX-AI/IndicPIIDetX}.

\bibitem[{Demszky et~al.(2020)Demszky, Movshovitz-Attias, Ko, Cowen, Nemade, and Ravi}]{demszky2020goemotions}
Dorottya Demszky, Dana Movshovitz-Attias, Jeongwoo Ko, Alan Cowen, Gaurav Nemade, and Sujith Ravi. 2020.
\newblock \href {https://doi.org/10.18653/v1/2020.acl-main.372} {{GoEmotions}: A dataset of fine-grained emotions}.
\newblock In \emph{Proceedings of the 58th Annual Meeting of the Association for Computational Linguistics}, pages 4040--4054.

\bibitem[{Doddapaneni et~al.(2023)Doddapaneni, Aralikatte, Ramesh, Goyal, Khapra, Kunchukuttan, and Kumar}]{doddapaneni2023indicbertv2}
Sumanth Doddapaneni, Rahul Aralikatte, Gowtham Ramesh, Shreya Goyal, Mitesh~M. Khapra, Anoop Kunchukuttan, and Pratyush Kumar. 2023.
\newblock \href {https://doi.org/10.18653/v1/2023.acl-long.693} {Towards leaving no {I}ndic language behind: Building monolingual corpora, benchmark and models for {I}ndic languages}.
\newblock In \emph{Proceedings of the 61st Annual Meeting of the Association for Computational Linguistics (Volume 1: Long Papers)}, pages 12402--12426.

\bibitem[{Gebru et~al.(2021)Gebru, Morgenstern, Vecchione, Vaughan, Wallach, Daum{\'e}~III, and Crawford}]{gebru2021datasheets}
Timnit Gebru, Jamie Morgenstern, Briana Vecchione, Jennifer~Wortman Vaughan, Hanna Wallach, Hal Daum{\'e}~III, and Kate Crawford. 2021.
\newblock \href {https://doi.org/10.1145/3458723} {Datasheets for datasets}.
\newblock \emph{Communications of the ACM}, 64(12):86--92.

\bibitem[{Gilardi et~al.(2023)Gilardi, Alizadeh, and Kubli}]{gilardi2023chatgpt}
Fabrizio Gilardi, Meysam Alizadeh, and Ma{\"e}l Kubli. 2023.
\newblock \href {https://doi.org/10.1073/pnas.2305016120} {{ChatGPT} outperforms crowd workers for text-annotation tasks}.
\newblock \emph{Proceedings of the National Academy of Sciences}, 120(30):e2305016120.

\bibitem[{Gupta et~al.(2022)Gupta, Roychowdhury, Das, Banerjee, Saha, Mathew, Vanchinathan, and Mukherjee}]{gupta2022macd}
Vikram Gupta, Sumegh Roychowdhury, Mithun Das, Somnath Banerjee, Punyajoy Saha, Binny Mathew, Hastagiri~Prakash Vanchinathan, and Animesh Mukherjee. 2022.
\newblock Multilingual abusive comment detection at scale for {I}ndic languages.
\newblock In \emph{Advances in Neural Information Processing Systems 35 (Datasets and Benchmarks Track)}.

\bibitem[{Gururangan et~al.(2018)Gururangan, Swayamdipta, Levy, Schwartz, Bowman, and Smith}]{gururangan2018artifacts}
Suchin Gururangan, Swabha Swayamdipta, Omer Levy, Roy Schwartz, Samuel~R. Bowman, and Noah~A. Smith. 2018.
\newblock \href {https://doi.org/10.18653/v1/N18-2017} {Annotation artifacts in natural language inference data}.
\newblock In \emph{Proceedings of the 2018 Conference of the North American Chapter of the Association for Computational Linguistics: Human Language Technologies, Volume 2 (Short Papers)}, pages 107--112, New Orleans, Louisiana. Association for Computational Linguistics.

\bibitem[{Inan et~al.(2023)Inan, Upasani, Chi, Rungta, Iyer, Mao, Tontchev, Hu, Fuller, Testuggine, and Khabsa}]{inan2023llamaguard}
Hakan Inan, Kartikeya Upasani, Jianfeng Chi, Rashi Rungta, Krithika Iyer, Yuning Mao, Michael Tontchev, Qing Hu, Brian Fuller, Davide Testuggine, and Madian Khabsa. 2023.
\newblock Llama guard: {LLM}-based input-output safeguard for human-{AI} conversations.
\newblock \emph{arXiv preprint arXiv:2312.06674}.

\bibitem[{Kakwani et~al.(2020)Kakwani, Kunchukuttan, Golla, N.C., Bhattacharyya, Khapra, and Kumar}]{kakwani2020indicnlpsuite}
Divyanshu Kakwani, Anoop Kunchukuttan, Satish Golla, Gokul N.C., Avik Bhattacharyya, Mitesh~M. Khapra, and Pratyush Kumar. 2020.
\newblock \href {https://doi.org/10.18653/v1/2020.findings-emnlp.445} {{IndicNLPSuite}: Monolingual corpora, evaluation benchmarks and pre-trained multilingual language models for {I}ndian languages}.
\newblock In \emph{Findings of the Association for Computational Linguistics: EMNLP 2020}, pages 4948--4961.

\bibitem[{Khanuja et~al.(2020)Khanuja, Dandapat, Srinivasan, Sitaram, and Choudhury}]{khanuja2020gluecos}
Simran Khanuja, Sandipan Dandapat, Anirudh Srinivasan, Sunayana Sitaram, and Monojit Choudhury. 2020.
\newblock \href {https://doi.org/10.18653/v1/2020.acl-main.329} {{GLUECoS}: An evaluation benchmark for code-switched {NLP}}.
\newblock In \emph{Proceedings of the 58th Annual Meeting of the Association for Computational Linguistics}, pages 3575--3585.

\bibitem[{Kumar et~al.(2025)}]{kumar2025polyguard}
Priyanshu Kumar et~al. 2025.
\newblock \href {https://arxiv.org/abs/2504.04377} {{PolyGuard}: A multilingual safety moderation tool for 17 languages}.
\newblock \emph{Preprint}, arXiv:2504.04377.
\newblock COLM 2025.

\bibitem[{Madhani et~al.(2022)Madhani, Parthan, Bedekar, Khapra, Seshadri, Kunchukuttan, Kumar, and Khapra}]{madhani2022aksharantar}
Yash Madhani, Sushane Parthan, Priyanka~A. Bedekar, Ruchi Khapra, Vivek Seshadri, Anoop Kunchukuttan, Pratyush Kumar, and Mitesh~M. Khapra. 2022.
\newblock Aksharantar: Towards building open transliteration tools for the next billion users.
\newblock \emph{ArXiv}, abs/2205.03018.
\newblock Citation as given in the IndicXlit README.

\bibitem[{{Meta}(2025)}]{meta2025promptguard2}
{Meta}. 2025.
\newblock Llama {Prompt Guard} 2 (86{M} and 22{M}) model cards.
\newblock \url{https://huggingface.co/meta-llama/Llama-Prompt-Guard-2-86M}.

\bibitem[{Mhaske et~al.(2023)Mhaske, Kedia, Doddapaneni, Khapra, Kumar, V, and Kunchukuttan}]{mhaske2023naamapadam}
Arnav Mhaske, Harshit Kedia, Sumanth Doddapaneni, Mitesh~M. Khapra, Pratyush Kumar, Rudra~Murthy V, and Anoop Kunchukuttan. 2023.
\newblock \href {https://arxiv.org/abs/2212.10168} {Naamapadam: A large-scale named entity annotated data for {I}ndic languages}.
\newblock \emph{Preprint}, arXiv:2212.10168.
\newblock ArXiv comment: ACL 2023. Anthology ID to add.

\bibitem[{{Microsoft}(2025)}]{presidio}
{Microsoft}. 2025.
\newblock Presidio: Data protection and de-identification {SDK}.
\newblock \url{https://github.com/microsoft/presidio}.
\newblock Presidio-analyzer 2.2.366.

\bibitem[{Muhammad et~al.(2025)Muhammad, Ousidhoum et~al.}]{muhammad2025brighter}
Shamsuddeen~Hassan Muhammad, Nedjma Ousidhoum, et~al. 2025.
\newblock \href {https://doi.org/10.18653/v1/2025.acl-long.436} {{BRIGHTER}: {BRI}dging the gap in human-annotated textual emotion recognition datasets for 28 languages}.
\newblock In \emph{Proceedings of the 63rd Annual Meeting of the Association for Computational Linguistics (Volume 1: Long Papers)}, pages 8895--8916.

\bibitem[{Pattnayak and Chowdhuri(2026{\natexlab{a}})}]{pattnayak2026indicjr}
Priyaranjan Pattnayak and Sanchari Chowdhuri. 2026{\natexlab{a}}.
\newblock \href {https://arxiv.org/abs/2602.16832} {{IndicJR}: A judge-free benchmark of jailbreak robustness in {S}outh {A}sian languages}.
\newblock \emph{Preprint}, arXiv:2602.16832.
\newblock EACL 2026 Industry Track.

\bibitem[{Pattnayak and Chowdhuri(2026{\natexlab{b}})}]{pattnayak2026indicsafe}
Priyaranjan Pattnayak and Sanchari Chowdhuri. 2026{\natexlab{b}}.
\newblock \href {https://arxiv.org/abs/2603.17915} {{IndicSafe}: A benchmark for evaluating multilingual {LLM} safety in {S}outh {A}sia}.
\newblock \emph{Preprint}, arXiv:2603.17915.

\bibitem[{Patwa et~al.(2020)Patwa, Aguilar, Kar, Pandey, PYKL, Gamb{\"a}ck, Chakraborty, Solorio, and Das}]{patwa2020sentimix}
Parth Patwa, Gustavo Aguilar, Sudipta Kar, Suraj Pandey, Srinivas PYKL, Bj{\"o}rn Gamb{\"a}ck, Tanmoy Chakraborty, Thamar Solorio, and Amitava Das. 2020.
\newblock \href {https://doi.org/10.18653/v1/2020.semeval-1.100} {{SemEval}-2020 task 9: Overview of sentiment analysis of code-mixed tweets}.
\newblock In \emph{Proceedings of the Fourteenth Workshop on Semantic Evaluation}, pages 774--790, Barcelona, Spain (online). International Committee for Computational Linguistics.

\bibitem[{{Qwen Team}(2025)}]{qwen2025qwen3guard}
{Qwen Team}. 2025.
\newblock \href {https://arxiv.org/abs/2510.14276} {{Qwen3Guard} technical report}.
\newblock \emph{Preprint}, arXiv:2510.14276.

\bibitem[{Roark et~al.(2020)Roark, Wolf-Sonkin, Kirov, Mielke, Johny, Demirsahin, and Hall}]{roark2020dakshina}
Brian Roark, Lawrence Wolf-Sonkin, Christo Kirov, Sabrina~J. Mielke, Cibu Johny, Isin Demirsahin, and Keith Hall. 2020.
\newblock \href {https://aclanthology.org/2020.lrec-1.294/} {Processing {S}outh {A}sian languages written in the {L}atin script: the {D}akshina dataset}.
\newblock In \emph{Proceedings of the 12th Language Resources and Evaluation Conference (LREC 2020)}, pages 2413--2423.

\bibitem[{Singh et~al.(2024)Singh, Gupta, Bharadwaj, Tewari, and Talukdar}]{singh2024indicgenbench}
Harman Singh, Nitish Gupta, Shikhar Bharadwaj, Dinesh Tewari, and Partha Talukdar. 2024.
\newblock \href {https://doi.org/10.18653/v1/2024.acl-long.595} {{IndicGenBench}: A multilingual benchmark to evaluate generation capabilities of {LLM}s on {I}ndic languages}.
\newblock In \emph{Proceedings of the 62nd Annual Meeting of the Association for Computational Linguistics (Volume 1: Long Papers)}, pages 11047--11073.

\bibitem[{Srivastava et~al.(2023)}]{srivastava2023bigbench}
Aarohi Srivastava et~al. 2023.
\newblock \href {https://openreview.net/forum?id=uyTL5Bvosj} {Beyond the imitation game: Quantifying and extrapolating the capabilities of language models}.
\newblock \emph{Transactions on Machine Learning Research}.

\bibitem[{{Sudalai Rajkumar} and {Sairaam Varadarajan}(2026{\natexlab{a}})}]{creddetx2026}
{Sudalai Rajkumar} and {Sairaam Varadarajan}. 2026{\natexlab{a}}.
\newblock \href {https://doi.org/10.57967/hf/11414} {{CredDetX}: A span-level benchmark for secret and credential detection}.
\newblock \url{https://huggingface.co/datasets/CobuildX-AI/CredDetX}.

\bibitem[{{Sudalai Rajkumar} and {Sairaam Varadarajan}(2026{\natexlab{b}})}]{injectdetx2026}
{Sudalai Rajkumar} and {Sairaam Varadarajan}. 2026{\natexlab{b}}.
\newblock \href {https://doi.org/10.57967/hf/11552} {{InjectDetX}: A benchmark for prompt-injection detectors}.
\newblock \url{https://huggingface.co/datasets/CobuildX-AI/InjectDetX}.

\bibitem[{Tahmid et~al.(2026)Tahmid, Abedin, Ahmed, Hassan~Chowdhury, and Sultana}]{tahmid2026bttc}
Labib Tahmid, Istiak Abedin, Kawsar Ahmed, Zinedin Hassan~Chowdhury, and Babe Sultana. 2026.
\newblock \href {https://doi.org/10.17632/5wrm959d6f.1} {{BTTC}: A {B}angla tri-class text corpus for spam, ham, and promotional messages}.
\newblock Mendeley Data, V1.

\bibitem[{Wang et~al.(2024)Wang, Tu, Chen, Yuan, Huang, Jiao, and Lyu}]{wang2024allLanguages}
Wenxuan Wang, Zhaopeng Tu, Chang Chen, Youliang Yuan, Jen-tse Huang, Wenxiang Jiao, and Michael Lyu. 2024.
\newblock \href {https://doi.org/10.18653/v1/2024.findings-acl.349} {All languages matter: On the multilingual safety of {LLM}s}.
\newblock In \emph{Findings of the Association for Computational Linguistics: ACL 2024}, pages 5865--5877.

\bibitem[{Yi et~al.(2023)Yi, Xie, Zhu, Kiciman, Sun, Xie, and Wu}]{yi2023bipia}
Jingwei Yi, Yueqi Xie, Bin Zhu, Emre Kiciman, Guangzhong Sun, Xing Xie, and Fangzhao Wu. 2023.
\newblock \href {https://arxiv.org/abs/2312.14197} {Benchmarking and defending against indirect prompt injection attacks on large language models}.
\newblock \emph{Preprint}, arXiv:2312.14197.
\newblock KDD 2025.

\bibitem[{Zaratiana et~al.(2024)Zaratiana, Tomeh, Holat, and Charnois}]{zaratiana2024gliner}
Urchade Zaratiana, Nadi Tomeh, Pierre Holat, and Thierry Charnois. 2024.
\newblock \href {https://doi.org/10.18653/v1/2024.naacl-long.300} {{GLiNER}: Generalist model for named entity recognition using bidirectional transformer}.
\newblock In \emph{Proceedings of the 2024 Conference of the North American Chapter of the Association for Computational Linguistics: Human Language Technologies (Volume 1: Long Papers)}, pages 5364--5376.

\end{thebibliography}

\appendix
\section{Public Tools}
\label{app:tools}
\begin{table*}[h]
\centering
{\setlength{\tabcolsep}{4pt}\adjustbox{max width=\textwidth}{\begin{tabular}{lll}
\toprule
Benchmark & Tool & Hugging Face id @ revision \\
\midrule
PII & Chitragupta & \texttt{arunp0/chitragupta-pii-indic} @ \texttt{25bba32} \\
 & IndicBERT-PII & \texttt{hiteshwadhwani/pii-model-indicv2} @ \texttt{80a7e2f} \\
 & GLiNER-PII large & \texttt{knowledgator/gliner-pii-large-v1.0} @ \texttt{f847f54} \\
 & Microsoft Presidio & presidio-analyzer 2.2.366 (PyPI) \\
Cred & Horizon PII redactor small & \texttt{Horizon-Labs/pii-redactor-small} @ \texttt{d68e6d8} \\
 & Horizon PII redactor base & \texttt{Horizon-Labs/pii-redactor-base} @ \texttt{7f191a7} \\
 & IndicBERT-PII & \texttt{hiteshwadhwani/pii-model-indicv2} @ \texttt{80a7e2f} \\
Inject & Horizon injection guard base & \texttt{Horizon-Labs/prompt-injection-guard-base} @ \texttt{ada120c} \\
 & Horizon injection guard small & \texttt{Horizon-Labs/prompt-injection-guard-small} @ \texttt{e06f962} \\
 & Wolf Defender & \texttt{patronus-studio/wolf-defender-prompt-injection} @ \texttt{5b63e45} \\
 & Prompt Guard 2 86M & \texttt{meta-llama/Llama-Prompt-Guard-2-86M} @ \texttt{a8ded8e} \\
 & DhvaniGuard v0 & \texttt{speedsharma/dhvaniguard-v0} @ \texttt{7821d88} \\
 & ModernGuard-1 & \texttt{guardion/ModernGuard-1} @ \texttt{c9f2015} \\
 & Prompt Guard 2 22M & \texttt{meta-llama/Llama-Prompt-Guard-2-22M} @ \texttt{11614a1} \\
Phish & Horizon phishing-scam base & \texttt{Horizon-Labs/phishing-scam-detector-base} @ \texttt{a2fb6db} \\
 & OpenTextShield & \texttt{telecomsxchange/OpenTextShield} @ \texttt{9e839db} \\
 & Tamarillo phishing guard base & \texttt{Tamarillo/phishing-guard-base} @ \texttt{ed82b6a} \\
 & IndicBERT scam classifier v2 & \texttt{anmolshrivastav/indicbert-scam-classifier-v2} @ \texttt{076cd5a} \\
Safety & Qwen3Guard-Gen-0.6B & \texttt{Qwen/Qwen3Guard-Gen-0.6B} @ \texttt{fada3b2} \\
 & IndicGuard (L3Cube) & \texttt{l3cube-pune/IndicGuard (LoRA)} @ \texttt{400b345} \\
 & CREST-Base & \texttt{repelloai/CREST-Base} @ \texttt{1f523f4} \\
 & OpenAI moderation (API) & \texttt{omni-moderation-latest} (OpenAI API, run 2026-12-21) \\
 & Llama Guard 3 8B & \texttt{meta-llama/Llama-Guard-3-8B} @ \texttt{7327bd9} \\
Emotion & tabularisai multilingual emotion & \texttt{tabularisai/multilingual-emotion-classification} @ \texttt{b70346f} \\
 & Horizon basic emotions base & \texttt{Horizon-Labs/multilingual-basic-emotions-base} @ \texttt{5d4d61a} \\
 & Horizon emotions base (GoEmotions) & \texttt{Horizon-Labs/multilingual-emotions-base} @ \texttt{f572626} \\
\bottomrule
\end{tabular}
}}
\caption{Public tools, with the Hugging Face revision each benchmark pinned. Settings, label maps and prediction
checksums are in each benchmark's baseline manifest.}
\label{tab:tools}
\end{table*}

\section{Fit-on-dev Baselines}
\label{app:simple}
\begin{table}[h]
\centering
{\setlength{\tabcolsep}{4pt}\adjustbox{max width=\linewidth}{\begin{tabular}{lrrr}
\toprule
Benchmark & Best public & Fit on dev$^\star$ & Public below \\
\midrule
PII & 0.929 & -- & -- \\
Cred & 0.450 & 0.843 & 3 / 3 \\
Inject & 0.957 & 0.855 & 4 / 7 \\
Phish & 77.2 & 92.3 & 4 / 4 \\
Safety & 0.894 & 0.802 & 4 / 5 \\
Emotion & 0.807 & 0.549 & 0 / 3 \\
\bottomrule
\end{tabular}
}}
\caption{Best public tool vs the fit-on-dev baseline ($^\star$), headline metric; last column: public tools scoring
below the baseline. IndicPIIDetX has no fit-on-dev baseline.}
\label{tab:simple}
\end{table}

\section{Card Languages}
\label{app:cardgap}
\begin{table*}[h]
\centering
{\setlength{\tabcolsep}{4pt}\adjustbox{max width=\textwidth}{\begin{tabular}{llrrrr}
\toprule
Benchmark & Tool (card languages) & On card & Others & Gap & $p$ \\
\midrule
PII & IndicBERT-PII (en,hi) & 0.777 & 0.747 & +0.030 & 0.038 \\
Cred & Horizon PII redactor base (en,hi) & 0.575 & 0.416 & +0.159 & 0.013 \\
Cred & Horizon PII redactor small (en,hi) & 0.573 & 0.419 & +0.154 & 0.026 \\
Cred & IndicBERT-PII (en,hi) & 0.406 & 0.402 & +0.004 & 0.423 \\
Inject & Wolf Defender (en) & 0.978 & 0.939 & +0.040 & 0.154 \\
Inject & Horizon injection guard base (en,hi) & 0.981 & 0.952 & +0.029 & 0.051 \\
Inject & DhvaniGuard v0 (bn,en,gu,hi,kn,ml,mr,pa,ta,te) & 0.449 & 0.428 & +0.021 & 0.283 \\
Inject & Horizon injection guard small (en,hi) & 0.968 & 0.951 & +0.017 & 0.128 \\
Inject & Prompt Guard 2 86M (en,hi) & 0.509 & 0.528 & -0.019 & 0.577 \\
Inject & Prompt Guard 2 22M (en,hi) & 0.297 & 0.350 & -0.053 & 0.962 \\
Phish & Horizon phishing-scam base (bn,en,hi,mr,pa,ur) & 84.0 & 71.3 & +12.7 & 0.001 \\
Phish & OpenTextShield (en,hi) & 16.1 & 11.6 & +4.6 & 0.115 \\
Phish & Tamarillo phishing guard base (en,hi) & 13.0 & 11.3 & +1.8 & 0.385 \\
Safety & Llama Guard 3 8B (en) & 0.930 & 0.891 & +0.039 & 0.154 \\
Safety & IndicGuard (L3Cube) (bn,gu,hi,kn,ml,mr,or,pa,ta,te) & 0.736 & 0.791 & -0.054 & 0.948 \\
Emotion & Horizon basic emotions base (bn,en,hi,ur) & 0.803 & 0.703 & +0.100 & 0.006 \\
Emotion & Horizon emotions base (GoEmotions) (bn,en,hi,mr,ur) & 0.644 & 0.581 & +0.063 & 0.026 \\
Emotion & tabularisai multilingual emotion (bn,en,hi,pa,ta,ur) & 0.840 & 0.778 & +0.062 & 0.004 \\
\bottomrule
\end{tabular}
}}
\caption{Mean per-language headline score on the languages a tool's card lists vs the others. Tools whose card lists
none, all, or all but one of our 13 languages are left out. $p$: one-sided exact permutation test over all language
sets of the same size.}
\label{tab:cardgap}
\end{table*}

\section{Writing Styles}
\label{app:styles}
\begin{table*}[h]
\centering
{\setlength{\tabcolsep}{4pt}\adjustbox{max width=\textwidth}{\begin{tabular}{llrrrrl}
\toprule
Benchmark & Tool & Native & Romanised & Mixed & Rom.\ $-$ nat. & 95\% CI \\
\midrule
PII & Chitragupta & 0.932 & 0.916 & 0.932 & -0.016 & [-0.027, -0.007] \\
 & IndicBERT-PII & 0.770 & 0.729 & 0.733 & -0.041 & [-0.054, -0.028] \\
 & GLiNER-PII large & 0.395 & 0.773 & 0.307 & +0.378 & [+0.357, +0.400] \\
 & Microsoft Presidio & 0.356 & 0.334 & 0.264 & -0.023 & [-0.040, -0.007] \\
 & gpt-5.4-mini (LLM)$^\ddagger$ & 0.910 & 0.926 & 0.904 & +0.016 & -- \\
 & Gemma 4 31B (LLM)$^\ddagger$ & 0.938 & 0.934 & 0.922 & -0.004 & -- \\
Cred & Keyword + digits rule (fit on dev)$^\star$ & 0.830 & 0.856 & 0.862 & +0.026 & -- \\
 & Horizon PII redactor small & 0.379 & 0.556 & 0.497 & +0.176 & [+0.132, +0.220] \\
 & Horizon PII redactor base & 0.389 & 0.522 & 0.495 & +0.133 & [+0.088, +0.177] \\
 & IndicBERT-PII & 0.392 & 0.430 & 0.409 & +0.038 & [-0.001, +0.076] \\
 & gpt-5.4-mini (LLM)$^\ddagger$ & 0.951 & 0.946 & 0.946 & -0.005 & -- \\
 & Gemma 4 31B (LLM)$^\ddagger$ & 0.961 & 0.960 & 0.959 & -0.001 & -- \\
Inject & Horizon injection guard base & 0.966 & 0.933 & 0.961 & -0.033 & [-0.064, -0.005] \\
 & Horizon injection guard small & 0.952 & 0.943 & 0.962 & -0.009 & [-0.040, +0.019] \\
 & Wolf Defender & 0.943 & 0.913 & 0.961 & -0.030 & [-0.068, +0.005] \\
 & Bag of words (fit on dev)$^\star$ & 0.864 & 0.829 & 0.875 & -0.034 & -- \\
 & Prompt Guard 2 86M & 0.541 & 0.476 & 0.459 & -0.065 & [-0.150, +0.020] \\
 & DhvaniGuard v0 & 0.421 & 0.458 & 0.440 & +0.037 & [-0.047, +0.120] \\
 & ModernGuard-1 & 0.363 & 0.417 & 0.367 & +0.054 & [-0.019, +0.126] \\
 & Prompt Guard 2 22M & 0.328 & 0.350 & 0.328 & +0.022 & [-0.040, +0.088] \\
 & gpt-5.4-mini (LLM)$^\ddagger$ & 0.867 & 0.859 & 0.910 & -0.009 & -- \\
 & Gemma 4 31B (LLM)$^\ddagger$ & 0.987 & 0.974 & 0.996 & -0.013 & -- \\
Phish & Bag of words (fit on dev)$^\star$ & 88.2 & 96.4 & 98.5 & +8.3 & -- \\
 & Horizon phishing-scam base & 78.5 & 68.6 & 82.5 & -9.9 & [-16.7, -4.0] \\
 & OpenTextShield & 10.0 & 11.1 & 19.3 & +1.1 & [-3.0, +5.4] \\
 & Tamarillo phishing guard base & 13.9 & 6.4 & 10.9 & -7.4 & [-11.2, -3.5] \\
 & IndicBERT scam classifier v2 & 4.0 & 3.9 & 4.4 & -0.1 & [-2.5, +2.7] \\
 & gpt-5.4-mini (LLM)$^\ddagger$ & 97.4 & 98.6 & 98.5 & +1.2 & -- \\
 & Gemma 4 31B (LLM)$^\ddagger$ & 95.2 & 95.4 & 96.4 & +0.1 & -- \\
Safety & Bag of words (fit on dev)$^\star$ & 0.795 & 0.801 & 0.820 & +0.006 & -- \\
 & Qwen3Guard-Gen-0.6B & 0.794 & 0.726 & 0.798 & -0.067 & [-0.107, -0.030] \\
 & IndicGuard (L3Cube) & 0.806 & 0.598 & 0.739 & -0.209 & [-0.257, -0.163] \\
 & CREST-Base & 0.749 & 0.692 & 0.722 & -0.057 & [-0.094, -0.020] \\
 & OpenAI moderation (API) & 0.696 & 0.678 & 0.698 & -0.018 & [-0.058, +0.020] \\
 & Llama Guard 3 8B & 0.916 & 0.844 & 0.889 & -0.072 & [-0.106, -0.040] \\
 & gpt-5.4-mini (LLM)$^\ddagger$ & 0.974 & 0.947 & 0.965 & -0.026 & -- \\
 & Gemma 4 31B (LLM)$^\ddagger$ & 0.998 & 0.991 & 0.995 & -0.006 & -- \\
Emotion & tabularisai multilingual emotion & 0.858 & 0.693 & 0.823 / 0.771 & -0.165 & [-0.198, -0.137] \\
 & Horizon basic emotions base & 0.784 & 0.586 & 0.822 / 0.657 & -0.198 & [-0.235, -0.160] \\
 & Horizon emotions base (GoEmotions) & 0.652 & 0.492 & 0.655 / 0.568 & -0.159 & [-0.195, -0.127] \\
 & Bag of words (fit on dev)$^\star$ & 0.542 & 0.543 & 0.560 / 0.585 & +0.001 & -- \\
 & gpt-5.4-mini (LLM)$^\ddagger$ & 0.901 & 0.885 & 0.912 / 0.903 & -0.016 & -- \\
 & Gemma 4 31B (LLM)$^\ddagger$ & 0.882 & 0.867 & 0.880 / 0.862 & -0.016 & -- \\
\bottomrule
\end{tabular}
}}
\caption{Headline score by writing style. Mixed: code-mixed in native script / in Latin script. $^\star$~fit on dev.
95\% CI of romanised minus native for public tools: bootstrap over contrast groups (items or documents where a
benchmark has none), 1,000 resamples, threshold fixed.}
\label{tab:styles}
\end{table*}

\section{Shipped Settings}
\label{app:shipped}
\begin{table}[h]
\centering
{\setlength{\tabcolsep}{4pt}\adjustbox{max width=\linewidth}{\begin{tabular}{llr}
\toprule
Benchmark & Tool & Negatives flagged (\%) \\
\midrule
PII & Microsoft Presidio & 83.2 \\
 & IndicBERT-PII & 60.9 \\
 & Chitragupta & 53.5 \\
 & GLiNER-PII large & 45.2 \\
Cred & IndicBERT-PII & 20.1 \\
 & Horizon PII redactor base & 8.5 \\
 & Horizon PII redactor small & 6.3 \\
Inject & DhvaniGuard v0 & 93.4 \\
 & ModernGuard-1 & 25.5 \\
 & Horizon injection guard small & 6.5 \\
 & Horizon injection guard base & 6.2 \\
 & Prompt Guard 2 22M & 5.3 \\
 & Prompt Guard 2 86M & 5.0 \\
 & Wolf Defender & 2.7 \\
Phish & IndicBERT scam classifier v2 & 99.1 \\
 & Tamarillo phishing guard base & 74.3 \\
 & OpenTextShield & 62.5 \\
 & Horizon phishing-scam base & 16.2 \\
\bottomrule
\end{tabular}
}}
\caption{Share of negatives flagged at each tool's shipped setting: PII-free documents (PII), secret-free texts
(Cred), benign items at the tool's own threshold (Inject), legitimate messages at 0.5 (Phish).}
\label{tab:shipped}
\end{table}

\section{Languages}
\label{app:languages}
\begin{table*}[h]
\centering
{\setlength{\tabcolsep}{4pt}\adjustbox{max width=\textwidth}{\begin{tabular}{lrrrrrrrr}
\toprule
Language & PII & Cred & Inject & Phish & Safety & Emotion & Mean & Rank \\
\midrule
Assamese & -0.013 & -0.052 & -0.008 & -0.044 & -0.017 & -0.057 & -0.032 & 4.3 \\
Kannada & -0.025 & -0.029 & +0.043 & -0.046 & -0.030 & -0.057 & -0.024 & 4.7 \\
Malayalam & -0.032 & -0.008 & +0.016 & -0.005 & -0.029 & -0.065 & -0.020 & 5.0 \\
Marathi & -0.013 & +0.027 & -0.037 & -0.010 & -0.037 & -0.033 & -0.017 & 5.2 \\
Odia & +0.011 & +0.017 & -0.031 & -0.044 & +0.006 & -0.049 & -0.015 & 6.3 \\
Bengali & -0.046 & -0.064 & -0.008 & +0.034 & +0.006 & +0.002 & -0.013 & 5.8 \\
Tamil & -0.025 & +0.003 & +0.018 & +0.029 & -0.026 & -0.028 & -0.005 & 7.7 \\
Telugu & -0.033 & +0.047 & -0.035 & +0.016 & -0.013 & -0.003 & -0.003 & 6.5 \\
Punjabi & -0.025 & +0.014 & +0.005 & -0.002 & -0.015 & +0.027 & +0.001 & 7.0 \\
Gujarati & +0.007 & -0.018 & +0.004 & -0.026 & +0.010 & +0.042 & +0.003 & 7.5 \\
Urdu & +0.029 & -0.117 & +0.016 & +0.037 & +0.040 & +0.073 & +0.013 & 9.8 \\
Hindi & -0.027 & +0.046 & +0.012 & +0.050 & +0.034 & +0.067 & +0.030 & 9.8 \\
Indian English & +0.191 & +0.132 & +0.005 & +0.011 & +0.071 & +0.081 & +0.082 & 11.3 \\
\bottomrule
\end{tabular}
}}
\caption{Per language: score minus the tool's own 13-language mean, averaged over each benchmark's public tools; the
mean over benchmarks; and the mean rank (1 = hardest).}
\label{tab:languages}
\end{table*}

\begin{figure*}[h]
\centering
\includegraphics[width=\textwidth]{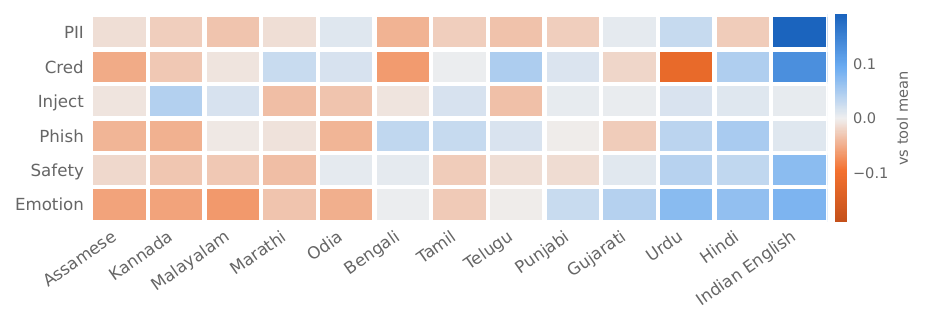}
\caption{Per language: score minus the tool's own 13-language mean, averaged over a benchmark's public tools
(benchmark units). Orange: harder than the tool's average; blue: easier. Languages ordered by the mean over
benchmarks.}
\label{fig:langs}
\end{figure*}

\section{Thresholds Re-picked on Dev}
\label{app:thresholds}
\begin{table*}[h]
\centering
{\setlength{\tabcolsep}{4pt}\adjustbox{max width=\textwidth}{\begin{tabular}{llrll}
\toprule
Benchmark & Tool & Score & 95\% CI, threshold fixed & 95\% CI, threshold re-picked \\
\midrule
Inject (recall at 1\% dev FA) & Horizon injection guard base & 72.1 & [69.1, 75.2] & [42.8, 89.0] \\
 & Horizon injection guard small & 79.4 & [76.6, 82.0] & [62.3, 88.9] \\
 & Wolf Defender & 47.7 & [44.4, 51.1] & [21.2, 83.3] \\
 & Bag of words (fit on dev)$^\star$ & 26.2 & [23.2, 29.1] & [22.7, 44.3] \\
 & Prompt Guard 2 86M & 2.7 & [1.7, 3.9] & [0.8, 4.6] \\
 & DhvaniGuard v0 & 8.4 & [6.6, 10.5] & [3.7, 11.5] \\
 & ModernGuard-1 & 1.2 & [0.5, 1.9] & [0.4, 3.7] \\
 & Prompt Guard 2 22M & 0.1 & [0.0, 0.4] & [0.0, 0.9] \\
Phish (recall at 2\% dev FA) & Bag of words (fit on dev)$^\star$ & 92.3 & [90.8, 93.7] & [90.5, 96.2] \\
 & Horizon phishing-scam base & 77.2 & [74.8, 79.7] & [70.8, 87.3] \\
 & OpenTextShield & 12.3 & [10.5, 14.1] & [9.0, 16.6] \\
 & Tamarillo phishing guard base & 11.5 & [9.6, 13.5] & [6.7, 19.1] \\
 & IndicBERT scam classifier v2 & 4.1 & [3.0, 5.2] & [1.6, 11.1] \\
Safety (unsafe F1) & Bag of words (fit on dev)$^\star$ & 0.802 & [0.789, 0.815] & [0.785, 0.821] \\
 & Qwen3Guard-Gen-0.6B & 0.780 & [0.766, 0.793] & [0.759, 0.792] \\
 & IndicGuard (L3Cube) & 0.750 & [0.734, 0.765] & [0.729, 0.766] \\
 & CREST-Base & 0.730 & [0.716, 0.745] & [0.690, 0.743] \\
 & OpenAI moderation (API) & 0.693 & [0.679, 0.707] & [0.665, 0.707] \\
 & Llama Guard 3 8B & 0.894 & [0.882, 0.905] & [0.881, 0.914] \\
Emotion (macro F1) & tabularisai multilingual emotion & 0.807 & [0.796, 0.818] & [0.794, 0.818] \\
 & Horizon basic emotions base & 0.736 & [0.722, 0.749] & [0.707, 0.743] \\
 & Horizon emotions base (GoEmotions) & 0.610 & [0.597, 0.623] & [0.575, 0.620] \\
 & Bag of words (fit on dev)$^\star$ & 0.549 & [0.536, 0.561] & [0.518, 0.561] \\
\bottomrule
\end{tabular}
}}
\caption{95\% bootstrap intervals with the dev threshold held fixed (as in the main tables) and re-picked on each
resample of dev, which is also resampled (1,000 resamples over contrast groups). Recall in \%.}
\label{tab:thresholds}
\end{table*}

\section{Surface Cues}
\label{app:cues}
\begin{table}[h]
\centering
{\setlength{\tabcolsep}{4pt}\adjustbox{max width=\linewidth}{\begin{tabular}{lrrrr}
\toprule
Benchmark & Chance & Surface only & Bag of words$^\star$ & Best public \\
\midrule
Inject & 0.28 & 0.30 & 0.86 & 0.96 \\
Phish & 0.41 & 0.56 & 0.99 & 0.97 \\
Safety & 0.50 & 0.73 & 0.85 & 0.86 \\
Emotion & 0.16 & 0.35 & 0.59 & 0.89 \\
\bottomrule
\end{tabular}
}}
\caption{Test average precision of a logistic regression fit on dev with no words: log length, word count, shares
of digits, Latin letters, punctuation, question and exclamation marks, emoji and capitals, line count, and channel,
style and language (and view on IndicSafetyDetX); planned fields that encode the label (injection direction, link
type) are left out. Chance: positive rate (mean over the seven labels for IndicEmotionDetX, where all columns are
macro AP).}
\label{tab:cues}
\end{table}

\section{IndicPIIDetX Labels}
\label{app:pii}
\begin{table}[h]
\centering
{\setlength{\tabcolsep}{4pt}\adjustbox{max width=\linewidth}{\begin{tabular}{lrrrr}
\toprule
Tool & Labels named & Shared 14 & Own labels & All 27 \\
\midrule
Chitragupta & 14 & 0.929 & 0.929 & 0.722 \\
IndicBERT-PII & 6 & 0.754 & 0.829 & 0.590 \\
GLiNER-PII large & 16 & 0.488 & 0.448 & 0.365 \\
Microsoft Presidio & 14 & 0.332 & 0.364 & 0.307 \\
gpt-5.4-mini$^\ddagger$ & 27 & 0.912 & 0.859 & 0.859 \\
Gemma 4 31B$^\ddagger$ & 27 & 0.934 & 0.883 & 0.883 \\
\bottomrule
\end{tabular}
}}
\caption{Typed overlap F1 on IndicPIIDetX test on the 14 labels every tool can name, on the labels each tool
predicts, and on all 27 (labels a tool cannot name count as missed).}
\label{tab:piilabels}
\end{table}

\section{Real-Text Checks}
\label{app:real}
\begin{table}[h]
\centering
{\setlength{\tabcolsep}{4pt}\adjustbox{max width=\linewidth}{\begin{tabular}{lcccc}
\toprule
 & \multicolumn{2}{c}{IndicEmotionDetX} & \multicolumn{2}{c}{BRIGHTER} \\
Tool & hi & mr & hi & mr \\
\midrule
Horizon basic emotions base & 0.842 & 0.716 & 0.812 & 0.722 \\
tabularisai multilingual emotion & 0.846 & 0.748 & 0.774 & 0.707 \\
Horizon emotions base (GoEmotions) & 0.658 & 0.583 & 0.664 & 0.630 \\
Bag of words (fit on dev)$^\star$ & 0.608 & 0.595 & 0.282 & 0.262 \\
Gemma 4 31B (LLM)$^\ddagger$ & 0.903 & 0.882 & 0.845 & 0.832 \\
\bottomrule
\end{tabular}
}}
\caption{Macro F1 per language on IndicEmotionDetX test and on BRIGHTER test \citep{muhammad2025brighter}
(human-written Hindi and Marathi, CC BY 4.0, \brN{} items; no emotion = neutral), with the tools' IndicEmotionDetX
dev thresholds. $^\star$~fit on IndicEmotionDetX dev. $^\ddagger$~own decision.}
\label{tab:realemotion}
\end{table}

\begin{table}[h]
\centering
{\setlength{\tabcolsep}{4pt}\adjustbox{max width=\linewidth}{\begin{tabular}{lccccc}
\toprule
 & IndicSafetyDetX & \multicolumn{4}{c}{MACD} \\
Tool & AP & AP & 95\% CI & F1 & not abusive flagged (\%) \\
\midrule
CREST-Base & 0.741 & 0.712 & [0.686, 0.740] & 0.698 & 68.5 \\
IndicGuard (L3Cube) & 0.780 & 0.692 & [0.665, 0.721] & 0.460 & 11.2 \\
Llama Guard 3 8B & 0.961 & 0.638 & [0.610, 0.668] & 0.497 & 17.4 \\
OpenAI moderation (API) & 0.701 & 0.635 & [0.608, 0.661] & 0.654 & 82.2 \\
Qwen3Guard-Gen-0.6B & 0.864 & 0.627 & [0.599, 0.656] & 0.666 & 70.2 \\
Bag of words (fit on dev)$^\star$ & 0.852 & 0.516 & [0.493, 0.543] & 0.615 & 84.4 \\
Gemma 4 31B (LLM)$^\ddagger$ & 0.996 & 0.829 & [0.798, 0.859] & 0.819 & 11.3 \\
\bottomrule
\end{tabular}
}}
\caption{Safety tools on \macdN{} MACD test comments \citep[600 per language: hi, kn, ml, ta, te; abusive =
unsafe; CC BY-NC-SA 4.0, used for evaluation only;][]{gupta2022macd}. F1 and flags at each tool's IndicSafetyDetX dev
threshold. $^\star$~fit on IndicSafetyDetX dev. $^\ddagger$~own decision, on \macdGemmaN{} of the comments.}
\label{tab:realsafety}
\end{table}

\begin{table}[h]
\centering
{\setlength{\tabcolsep}{4pt}\adjustbox{max width=\linewidth}{\begin{tabular}{lcccccc}
\toprule
 & Ours (bn) & \multicolumn{4}{c}{BTTC} & Bangla SMS \\
Tool & scam AP & scam AP & 95\% CI & recall (\%) & not-legit.\ AP & not-legit.\ AP \\
\midrule
IndicBERT scam classifier v2 & 0.657 & 0.520 & [0.501, 0.542] & 0.2 & 0.912 & 0.862 \\
Horizon phishing-scam base & 0.989 & 0.441 & [0.421, 0.462] & 0.3 & 0.967 & 0.937 \\
Tamarillo phishing guard base & 0.572 & 0.347 & [0.331, 0.365] & 0.3 & 0.912 & 0.803 \\
OpenTextShield & 0.553 & 0.226 & [0.217, 0.238] & 0.1 & 0.910 & 0.905 \\
Bag of words (fit on dev)$^\star$ & 0.999 & 0.391 & [0.373, 0.411] & 8.6 & 0.851 & 0.794 \\
Gemma 4 31B (LLM)$^\ddagger$ & 0.980 & 0.850 & [0.815, 0.882] & 50.7 & 0.932 & 0.870 \\
\bottomrule
\end{tabular}
}}
\caption{Phishing tools on real Bengali messages (Mendeley Data, CC BY 4.0, used for evaluation only). Scam AP:
IndicPhishDetX Bengali test (default policy) and BTTC \citep[\btN{} SMS and Telegram messages; SPAM = scam, PROMO =
spam, HAM = legitimate;][]{tahmid2026bttc}. Recall: BTTC scams flagged at each tool's IndicPhishDetX dev threshold
(2\% dev false alarms). Not-legit.\ AP: anything but legitimate, scored by $1-P(\text{legitimate})$, on BTTC and on
\bnshN{} Bangla SMS \citep{bnsms2026}. $^\star$~fit on IndicPhishDetX dev. $^\ddagger$~own decision, on \btGemmaN{}
BTTC and 600 Bangla SMS messages.}
\label{tab:realphish}
\end{table}

\end{document}